\documentclass{article}

\PassOptionsToPackage{numbers, sort&compress}{natbib}

\usepackage{genai4health_2026}    % official workshop final style; do not load neurips_2026 again

\usepackage[utf8]{inputenc}
\usepackage[T1]{fontenc}
\usepackage{hyperref}
\usepackage{xurl}                  % lets long URLs break anywhere in the bib
\usepackage{booktabs}
\usepackage{array}   % >{\raggedright\arraybackslash} in p{} columns
\usepackage{amsfonts}
\usepackage{nicefrac}
\usepackage{microtype}
\usepackage{xcolor}
\usepackage{graphicx}
\usepackage{multirow}
\usepackage{float}      % [H]: place figures exactly where declared
\usepackage{rotating}   % sidewaystable: landscape tables for wide content
\usepackage[export]{adjustbox}  % `center` key: bleed wide figures into the margins


\newif\ifshowillustrative
\showillustrativetrue          % <<< SET TO \showillustrativefalse BEFORE SUBMITTING

\title{Clinical Journey Crew: An Agentic Framework for Evidence-Grounded
       Longitudinal Summarization of Pediatric ASD Therapy Notes}

\author{%
  Yuri Zaidan \\
  Pontif\'{\i}cia Universidade Cat\'{o}lica do Rio Grande do Sul \\
  Porto Alegre, Brazil \\
  \texttt{y.zaidan@edu.pucrs.br}
  \And
  Duncan Dubugras Alcoba Ruiz \\
  Pontif\'{\i}cia Universidade Cat\'{o}lica do Rio Grande do Sul \\
  Porto Alegre, Brazil \\
  \texttt{duncan.ruiz@pucrs.br}
}

\begin{document}

\maketitle

\begin{abstract}
Children with autism spectrum disorder (ASD) attend several developmental
therapies across their clinical journey. Those therapies produce hundreds of
free-text, multi-specialty session notes that record temporal observations such
as responses, milestones and challenges. Reconciling them relies on manual chart
review over months of text, on top of a full day of in-session work. We
demonstrate \emph{Clinical Journey Crew}, an agentic framework that orchestrates
\emph{temporal summarization} over a patient's accumulated record and produces
evidence-grounded reports using only open-weight models on institution-local
hardware, so that no clinical text leaves the provider. To prevent hallucination,
generative capacity is confined to a bounded
generate--verify--critique--repair--abstain loop: a local model proposes claims
with verbatim evidence, deterministic validators adjudicate, and the loop repairs
an unsupported claim or executes a fail-safe abstention. Retrieval is left deliberately deterministic,
making cross-patient conflation structurally impossible rather than
prompt-mitigated. On 4{,}031 Portuguese therapy notes from 15 pediatric patients
across seven specialties, the loop resolves 84.9\% of notes on the initial pass
and recovers 87.7\% of the remaining failures to strict verbatim compliance; the
abstention path engages on 0.50\% of note-dimensions, which are withheld rather
than emitted without support. We describe the architecture, the four-dimension
report structure, and a three-part evaluation framework: grounding and cost
metrics captured on every run, a blinded therapist task measuring omitted
temporal claims, and a nine-construct clinical rubric. Because adjudication is deterministic rather than
model-mediated, every claim's fate is attributable to a named check with a stated
criterion: clinical auditability, not accuracy alone. The framework is
not intended to replace clinical judgment, but to act as an AI lens over the ASD
clinical journey that amplifies temporal observations and eases the cognitive
fatigue of chart review.
\end{abstract}

% ===========================================================================
\section{Why longitudinal summarization, and why now}
% ===========================================================================

Autism is common and increasingly recognized worldwide. In the United States,
recent surveillance estimates that 1 in 31 eight-year-old
children has ASD~\citep{shaw2025prevalence}, while the Lancet Commission places
roughly 78 million people on the spectrum
globally~\citep{lord2022lancet}. In Brazil, the 2022 census found 2.6\% of
children aged 5--9 with a reported professional diagnosis, roughly 1 in
38~\citep{ibge2023censo}.

Brazil exemplifies this demand at scale. Following a 2022 regulatory mandate
requiring private health plans to provide uncapped coverage for developmental
therapies, including occupational therapy (OT), physical therapy (PT) and
speech-language pathology (SLP), across pervasive developmental
disorders~\citep{ans2022cobertura}, the private health sector reported that
spending on ASD care surged: by 2023 it had surpassed oncology in total private
medical expenditure, 9.0\% against 8.7\%~\citep{fenacor2024autismo}. The
operational consequence is immediate: a rapidly expanding volume of therapy
sessions, each generating a clinical note.

Children with autism commonly attend several specialties
concurrently~\citep{hyman2020identification,li2025scaling}, each keeping its own
running record. Judging whether a program works therefore means reading across records
that only partly agree: a communication strategy introduced in SLP may surface as
a behavioral gain in OT months later, or not at all. Language models have been
applied to autism clinical observation directly~\citep{feng2024autism}, but not
to the accumulated longitudinal record.

This documentation load is not incidental to the work; it predicts who leaves it.
Among providers serving individuals with autism, workload is one of the strongest
predictors of emotional exhaustion~\citep{bottini2020burnout}, and elevated
burnout, depression and anxiety are documented in the
workforce~\citep{alenezi2022burnout}: sessions run back to back, write-up
follows, and chart review is the part that gets compressed. Automating it,
however, meets the particular difficulties of generative AI in clinical
settings. Models summarizing clinical text hallucinate fluently, and therefore
undetectably~\citep{vanveen2024adapted,asgari2025framework,han2024towards}; they degrade over long
contexts~\citep{wornow2025context}, are sensitive to what retrieval places before
them~\citep{liu2024lost,cuconasu2024power,myers2025evaluating}, and reason in ways that
are brittle and hard to audit after the fact~\citep{khatwani2025brittleness}.
Evaluation is contested too: clinical retrieval-augmented systems need assessment
built around clinical reasoning rather than surface
overlap~\citep{potluri2025carerag,cabitza2026evidence,fleming2024medalign}, yet reviews of
discharge-summary generation
find a field dominated by proprietary models scored largely by $n$-gram
overlap~\citep{molino2026automatic,vishwanath2026general}. None of this suits a setting where notes
cannot leave the building, a missed regression matters more than a phrasing
difference, and a clinician may need to know why a given sentence is there.

\textbf{What we demonstrate.} Clinical Journey Crew produces evidence-grounded
longitudinal reports over a real pediatric autism corpus using open-weight models
on local hardware, allocating generative capacity narrowly: a model proposes
claims with the verbatim evidence for them, deterministic validators decide what
survives, and a bounded loop repairs what fails or abstains. We contribute the
two-layer architecture, measured behavior of the grounding loop over 4{,}031 real
clinical notes including the rate at which it declines to emit, and an evaluation
framework treating omission as a first-class failure mode.

% ===========================================================================
\section{System overview}
% ===========================================================================

\textbf{Intended users and use context.} The target users are ASD therapists,
such as OT, PT and SLP practitioners, at a Brazilian multi-specialty clinic
serving pediatric autism patients. The use context is preparation: before
writing a periodic progress report, before a family meeting, or before a case
discussion, a therapist selects a patient, a specialty and a date window, and the
system returns a structured reading of that period with every statement linked to
the sessions that support it. It deliberately does not draft the clinical report
the therapist signs.

\textbf{Report structure.} Four dimensions, arrived at with clinician input:
\emph{conduta} (programs carried out), \emph{marcos} (milestones and skill
acquisition), \emph{desafios} (challenges, refusals, dysregulation, regression)
and \emph{fatores externos} (family reports, medication changes, school events,
absences). They correspond to what therapists reported asking when re-reading a
record: what did we do, what moved, what is stuck, and what outside the room
might explain it. Each dimension is extracted, cited and validated
independently; the last two are then presented together in one section of the
report, since a therapist reading about a refusal wants the week's context beside
it.

\textbf{Retrieval is deliberately deterministic.} Generative capacity is
allocated to a single pattern, applied at two points in the pipeline: a model
proposes, deterministic code adjudicates, and a bounded loop repairs what fails
or abstains. Retrieval is not part of that allocation. Notes are selected by
metadata alone (patient, specialty, date window), so no text belonging to another
patient can enter a generation prompt at all; conflation is prevented by
construction rather than by prompt instruction. It also mirrors the practice the
therapists we work with described, where preparing a report means scoping to one
patient, one specialty and a period rather than reading across the caseload.

\textbf{Two layers, one boundary.} Layer~1 emits only claims that cite note
identifiers, carry a verbatim span and survive the validator chain; Layer~2 is
interpretive commentary, fenced off from the notes as
Section~\ref{sec:produced} describes.

\textbf{Deployment.} Generation and per-note extraction use Qwen2.5-14B and
verification Qwen2.5-7B, served by a local Ollama instance on a single
workstation GPU, with notes and extracted dimensions in PostgreSQL. The interface
is a Flask application with streamed generation, a report timeline and DOCX/PDF
export. Nothing in the serving path calls outside the institution, which is what
made deployment possible and is achievable with open-weight models at this
scale~\citep{vaish2026benchmarking,li2025medbot}.

% ===========================================================================
\section{How a report is produced}
\label{sec:produced}
% ===========================================================================

\begin{figure}[H]
\centering
\IfFileExists{fig/agent_schema.png}{%
  \includegraphics[width=\textwidth]{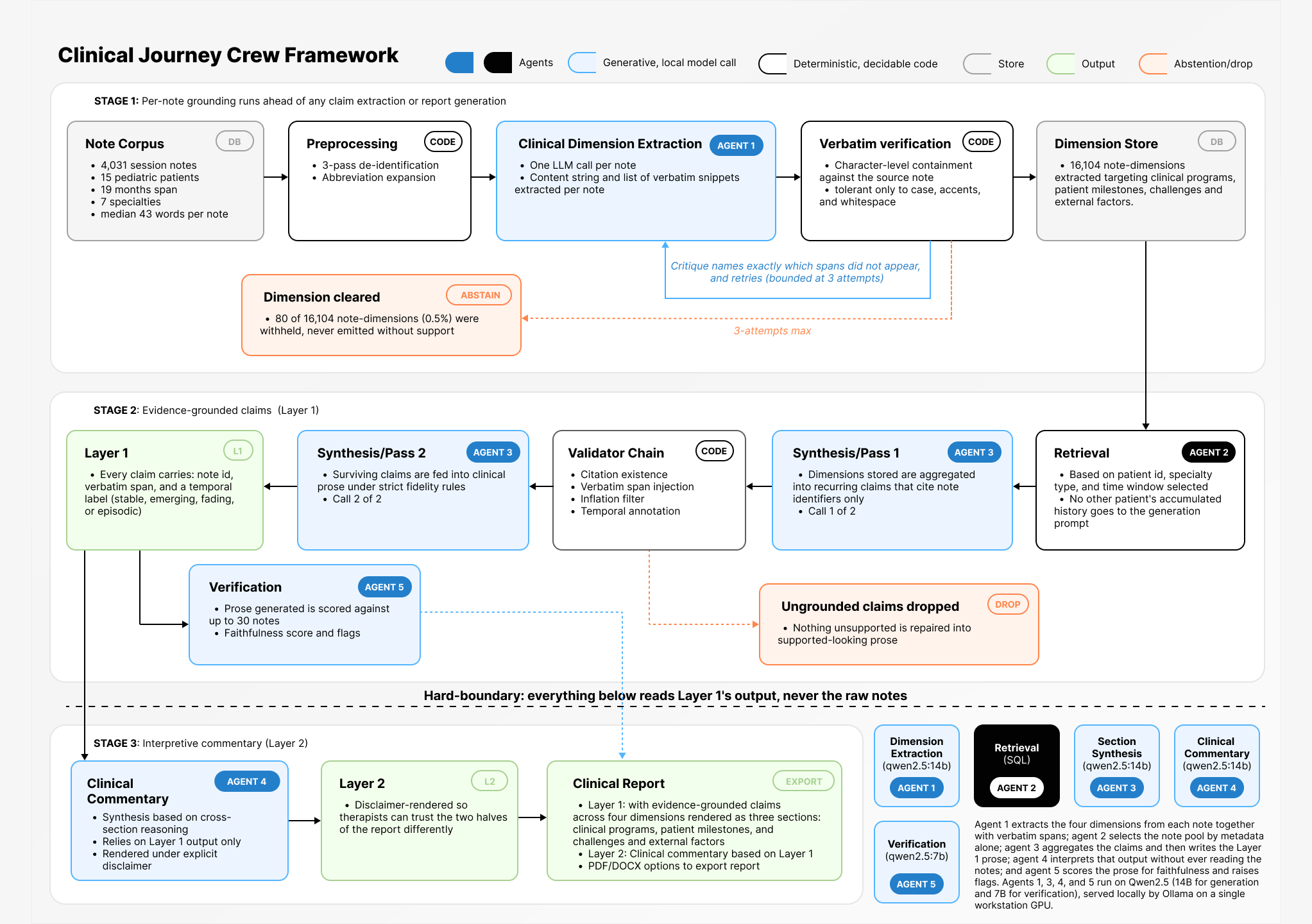}%
}{%
  \fbox{\begin{minipage}[c][0.7143\textwidth][c]{0.975\textwidth}%
  \centering\footnotesize\itshape
  Placeholder. Export the schema to \texttt{fig/agent\_schema.png}.\\[2pt]
  Space is reserved at 1.40:1, the tallest aspect that keeps the body at five pages.
  \end{minipage}}%
}
\caption{The five agents and the deterministic gates they answer to. Generative
capacity is confined to agents 1, 3, 4 and 5; agent~2 is deterministic SQL by
design rather than a model call, and agent~3 runs twice. Per-note extraction is
adjudicated by a verbatim verifier with a bounded repair loop: 84.9\% of notes
comply on the first attempt, 15.1\% enter repair, 87.7\% of those are rescued and
the rest are cleared. Claim synthesis is adjudicated by the validator chain. Nothing below the boundary reads the raw notes.}
\label{fig:schema}
\end{figure}

The pipeline runs in three stages, one per band of Figure~\ref{fig:schema}:
per-note grounding, which precedes any report; synthesis of the
evidence-grounded layer; and interpretive commentary over that layer alone.

% ---------------------------------------------------------------------------
% AGENT SCHEMA. Replaces the former Table 1 (five agents / models / status) and
% Table 2 (grounding-loop outcomes); both were deleted when this went in.
%
% ASPECT RATIO IS LOAD-BEARING. The body holds five pages only while the image
% is 1.40:1 (width:height) or WIDER. Measured against this exact manuscript:
% 1.40:1 ends the body on page 5; 1.39:1 spills onto page 6. Re-check the page
% count after any edit to the figure or the surrounding prose.
%
% The caption carries the loop rates itself, so removing Table 2 costs no
% evidence even if the exported artwork does not annotate them. Section 5 also
% states all of them inline.
% ---------------------------------------------------------------------------

\textbf{Stage 1: per-note grounding.} Notes first pass a fully deterministic
stage: three-pass de-identification (registration numbers, relational
mentions such as \emph{m\~{a}e Maria}, and a corpus-wide name-token set), then
expansion of a curated 27-entry abbreviation map, de-identification first so
registration numbers collapse before their prefixes would be expanded. Each note
then receives one extraction call returning, per dimension, a content string and
a list of \emph{verbatim} spans. What follows is the system's central mechanism,
and it is a loop rather than a pipeline stage: a deterministic verifier checks
every span character-by-character against the source note, tolerant only to
case, accents and whitespace, and on failure the critique is specific, naming
exactly which spans did not appear and instructing the model either to
substitute a different verbatim span or to clear the dimension. Attempts are
bounded at three, after which the offending spans are dropped and any
unsupported dimension cleared, so an unverifiable extraction is never emitted.

\textbf{Stage 2: evidence-grounded claims.} For each dimension the Section
Synthesis agent runs two passes: a model call aggregates pre-extracted content
into recurring claims citing note identifiers only, the claims pass the
deterministic validator chain (citation existence, verbatim span injection, the
inflation filter, temporal annotation), and a second call turns survivors into
clinical prose under strict fidelity rules. That the Verification agent is smaller and
separate from the generator is deliberate, mirroring the verifier-not-generator
pattern in clinical extraction~\citep{valiev2026ace,saban2026hybrid}. Substring
containment and evaluative-term matching are decidable, and that matters here
more than accuracy alone: every claim's fate is attributable to a named check
with a stated criterion, so a clinician or auditor asking why a statement was
kept, rewritten or withheld gets an objective answer rather than a model's
account of its own reasoning. A loop that could not decline would launder
unsupported claims into supported-looking ones, so abstention is a first-class
output~\citep{dang2025knowguard}. One validator is designed but not yet
deployed: a \emph{temporal consistency check} would compare each claim's
asserted trajectory against the one the chain already computes from its evidence
dates (Appendix~\ref{app:metrics}), so that a claim implying progression while
its evidence clusters early becomes unsupported in the sense the inflation
filter handles on the evaluative axis.
Temporal structure in Portuguese clinical narrative is hard to annotate
reliably~\citep{fernandes2026temporal}, so we prefer a decidable check to a
model judgment.

\textbf{Structure and longitudinal handling.} Every object is typed
(Appendix~\ref{app:schema}). A note yields four dimensions, each a content
string plus a list of verbatim spans; a claim carries its text, a list of
evidence entries (note identifier, session date, span), its first and last
evidence date, and a trajectory tag. Repeated observations are not collapsed
before synthesis, because recurrence is what the aggregation step looks for: one
claim cites every note that supports it, so its date span and tag record how
often and when. Conflicting observations are not reconciled. No step compares
claims for contradiction, so two grounded and opposed claims both survive with
their own citations, side by side and dated, and the therapist judges; the only
deterministic signal of change is the trajectory tag. Contradiction handling is
unmeasured (Section~\ref{sec:limits}).

\textbf{Stage 3: interpretive commentary.} The Clinical Commentary agent reads
Layer 1's output only, never the raw notes, and its prose is rendered under an
explicit disclaimer, which is what lets a therapist trust the two halves of the
document differently. Two components here are likewise designed but not
running end-to-end, and no result below depends on either: a report-level
sufficiency verdict with explicit abstention, and the blinded therapist
reference standard of Section~\ref{sec:eval}.

\textbf{Layer 2 audit.} Commentary may use general clinical knowledge, so it
cannot meet the verbatim contract; we measure what it introduces instead. A
deterministic scan of 28 stored runs (678 sentences) compares each commentary
with the Layer~1 text it was written from. It finds 8 diagnostic, medication or
prognostic terms that Layer~1 lacks (2, 5 and 1), about 1.2 per 100 sentences,
no recommendation language, and no number that Layer~1 does not contain; 69.2\%
of sentences carry a hedge marker. Only 27.7\% of its content words occur in
Layer~1, as expected of text allowed to add background. The scan is lexical and
does not judge whether a match is a patient-specific claim.

\section{Evaluation framework}
\label{sec:eval}
% ===========================================================================

Reports of this kind fail in two directions, and the literature detects one far
better than the other. Precision failures, a fabricated milestone or an
unsupported ``significant improvement'', are visible to anyone holding the notes;
recall failures are invisible by construction, since nothing in the output
signals what the model did not mention. We therefore separate what is
\emph{measured} on every run from what is \emph{targeted} by a therapist study
still to be administered, and say which is which throughout.

\textbf{Measurements, computed continuously and without humans.}
\emph{Correctness} centers on the \emph{claim grounding rate} (CGR), decomposed
into $\mathrm{CGR_{note}}$, the share of evidence citations resolving to notes in
the retrieval pool; $\mathrm{CGR_{infl}}$, the share of claims surviving the
inflation filter; and the end-to-end $\mathrm{CGR_{comp}}$, surviving claims
over claims emitted. An independent 7B faithfulness pass adds a semantic check
and catches a class the deterministic checks cannot: a correct span framed in a
temporal context the evidence dates do not support. \emph{Efficiency} records
tokens in and out per call and wall-clock latency per phase.
\emph{Reliability} records Jaccard overlap of surviving claim sets across $K$
identical runs at fixed temperature 0. CGR is best read as a \emph{contract} rather than a
score; Section~\ref{sec:evidence} reports what the filters removed.

\textbf{Targets, addressed by a two-task therapist study.} The study poses three
questions in the order a clinical reader asks them, and the first is the one
automated metrics cannot reach. \emph{Does the report capture what a therapist
would have captured?} Therapists read a patient-window's notes with no report
visible and enumerate the temporal claims they would expect per dimension, each
with supporting note ids and a salience rating. Blinding against the raw notes
\emph{rather than against system output} is what keeps the evaluation from being
self-contained: built independently of any system version, the reference set
scores every pipeline variant offline, including variants that do not exist yet,
whereas showing a therapist a report and asking what is missing measures one
version and anchors the annotator on its framing. Embedding similarity then
\emph{proposes} candidate reference--system pairs and a human adjudicates each
blind to provenance; we report salience-weighted recall alongside raw recall, and
inter-annotator overlap on a doubly annotated subset as the human ceiling.
\emph{Are the claims trustworthy?} The measurements above answer this
continuously, and the therapist task corroborates them against the notes.
\emph{Is the report useful?} This follows from neither and is the second
therapist task, on rendered reports, using a nine-construct, 27-item Likert
rubric whose provenance is deliberately mixed: five constructs adapt validated
documentation instruments~\citep{stetson2012pdqi9,burke2014qnote}, two extend
them with pt-BR and cross-specialty components, and two are novel here,
covering \emph{temporal coherence}, which no validated instrument addresses
because none concerns multi-session longitudinal notes, and \emph{layer
separation} (Appendix~\ref{app:rubric}). The rubric is part of our approved
ethics protocol, so it is ready to administer rather than merely specified.

% ===========================================================================
\section{Deployment evidence}
\label{sec:evidence}

% ===========================================================================

\textbf{Corpus.}\footnote{Approved by the institutional research ethics
committee (\emph{Comit\^{e} de \'{E}tica em Pesquisa}) of the authors' university
under Brazilian National Health Council Resolutions 466/2012 and 510/2016;
informed consent, a data-use agreement and written clinic authorization were
obtained, and the Section~\ref{sec:eval} instrument is part of the approved
protocol. CEP-PUCRS, CAAE 94251025.9.0000.5336, parecer 8.079.187, approved
20 December 2025.} The system operates against 4{,}031 session notes recorded
between September 2024 and March 2026, from 15 pediatric patients seen by 35
professionals across seven specialties: psychotherapy 1{,}331 notes, OT 1{,}035,
\emph{psicopedagogia} 655 (a Brazilian specialization for learning difficulties,
with no English equivalent), SLP 479, PT 236, applied behavior analysis 234,
nutrition 61. Patients are 6.6 to 16.3 years old (median 7.7) and attend a median
of four specialties; records run a median of 11.2 months and 257 notes per
patient (range 17--587). Notes are telegraphic, a median of 43 words:
individually trivial documents whose clinical meaning exists only in aggregate.

\textbf{Grounding loop behavior.} Over the 4{,}026 notes with per-note telemetry,
84.9\% (3{,}417) were verbatim-compliant on the first
attempt and 15.1\% (609) entered the repair loop; of those, the specific critique
rescued 87.7\% (534) to full compliance, while 75 exhausted their three attempts
and were abandoned, clearing 0.50\% (80) of all note-dimensions. Put as an ablation of the loop,
first-pass compliance of 84.9\% rises to 98.1\% (3{,}951 notes) with it, and
the other 609 notes would otherwise reach synthesis with at least one span absent
from the source. The residue matters more than its size: that
the abstention path fires at all shows repair is bounded by verification rather
than substituting for it.

\textbf{Operating characteristics.} Offline extraction costs a median of
5.3~seconds per note on one 16~GB consumer GPU (NVIDIA RTX 5060 Ti), 14.3~GPU-hours
for the corpus. One report over one specialty and a 90-day window
completed in 2m~24s on 33{,}369 input and 3{,}690 output tokens, emitting 22
claims, all surviving; over 26 runs, 7--26 claims (median 13), 1.6--9.4~min.
Appendix~\ref{app:screens} shows the deployed interface end to end.

\textbf{What the filters cost, and what the verifier adds.} Production runs
routinely reach $\mathrm{CGR_{comp}}=1.0$, as the contract framing predicts:
the filters sit upstream of emission, so a saturated value means nothing
ungrounded reached the report and the informative quantity is what was removed.
Very little is: the filter dropped 1 of 128 citation-validated claims, and
removing the prompt's rule against evaluative vocabulary left that unchanged
over eight paired windows (Appendix~\ref{app:metrics}). The 7B
pass meanwhile catches what the deterministic checks cannot: claims citing a
correct span but framing it in a temporal context the evidence dates do not
support. That observed failure motivates the temporal check of
Section~\ref{sec:produced}.

\textbf{What the demonstration shows.} The running system on the corpus above,
one local GPU, no network: an attendee picks a patient, specialty and window;
the report streams section by section; any claim expands to the notes it cites,
each with the verbatim span and session date it rests on, alongside its date
span and trajectory tag; then the Layer~2 boundary with its disclaimer, and
DOCX export.

% ===========================================================================
\section{Limitations and responsible use}
\label{sec:limits}
% ===========================================================================

The corpus is single-site, Portuguese, covers 15 patients and cannot be released,
so nothing here establishes generalization across institutions, languages or
documentation cultures; note-level results cover 4{,}031 notes, but the patient
count binds any clinical claim. The temporal consistency check, the report-level
sufficiency verdict, the therapist reference standard and the Jaccard target are
all stated rather than deployed or measured; the inflation ablation is measured
but small, 128 claims against a 30-term lexicon rather than inflation at large. Grounding is enforced against
\emph{the notes}, which makes them the ceiling: what a therapist did not record
cannot be summarized, and note-taking practice varies by professional in ways the
system reproduces faithfully. Finally, this is a reading aid, not validated for
autonomous use, its Layer 2 commentary explicitly not evidence-grounded.

Because $\mathrm{CGR}$ is 1.0 by construction, it certifies the contract, not
clinical correctness or completeness; Table~\ref{tab:status} separates what has
been measured from what is designed.

\begin{table}[t]
\centering
\footnotesize
\caption{Measured and unmeasured components. Measured rows are re-derivable from
the run logs and database; the remainder are designed, and ethics-approved where
they involve therapists, but not run.}
\label{tab:status}
\begin{tabular}{@{}>{\raggedright\arraybackslash}p{0.25\linewidth}>{\raggedright\arraybackslash}p{0.12\linewidth}>{\raggedright\arraybackslash}p{0.57\linewidth}@{}}
\toprule
Component & Status & Evidence or gap \\
\midrule
Verbatim repair loop & Measured & 84.9\% first pass, 98.1\% after repair; 80 of 16{,}104 dimensions cleared \\
Inflation filter and prompt rule & Measured, small & 1 of 128 claims dropped; ablation $-0.1$ points over 8 windows \\
Citation validation & Measured & $\mathrm{CGR_{comp}}=1.0$; at most 0.8\% of claims lost \\
Layer 2 introduces no specifics & Measured & 8 terms absent from Layer 1 in 678 sentences; no recommendations or new numbers \\
\midrule
Run-to-run reliability (Jaccard) & Not run & Designed; needs repeated generation \\
Temporal consistency check & Not deployed & Designed; tags computed, not checked against wording \\
Sufficiency verdict & Not deployed & Designed \\
Therapist standard and rubric & Not run & Sample and instruments ready; no annotations \\
Stage-2 ablation (no pre-extraction) & Not run & Needs a raw-note baseline arm \\
Contradiction handling & Not measured & No reconciliation step exists (Section~\ref{sec:produced}) \\
\bottomrule
\end{tabular}
\end{table}

% ===========================================================================
\section{Next steps}
% ===========================================================================

The evaluation of Section~\ref{sec:eval} runs against a frozen sample: ten
patient--window pairs from one specialty, stratified into five low- and five
high-density windows across eight- and twenty-four-week spans, 8 to 60 notes
each, with two to three therapists annotating and four windows twice for the
human ceiling. The sample is timestamped before annotation, so the reference
standard cannot drift with the system it scores. Beyond it, we will run
repeated generation on the same windows to measure run-to-run reliability, and
add a raw-note baseline arm to isolate what pre-extraction contributes to the
claim stage.

% ===========================================================================
% ACKNOWLEDGMENTS — restored for camera-ready (CAPES wording is verbatim; do not paraphrase).
%
% Must NOT appear in the anonymous submission: the CFP forbids "identifying
% acknowledgments" and the neurips_2026 template says acknowledgments belong in
% the final paper only.
%
% CAPES Portaria 206/2018 makes this acknowledgment mandatory for CAPES-funded
% work and prescribes the wording below verbatim; non-compliance can affect
% future CAPES support. Do not paraphrase it.
%
\begin{ack}
This study was financed in part by the Coordena\c{c}\~{a}o de Aperfei\c{c}oamento de
Pessoal de N\'{\i}vel Superior --- Brasil (CAPES) --- Finance Code 001.
\end{ack}
% ===========================================================================

\bibliographystyle{unsrtnat}
\bibliography{references}

\clearpage
\appendix

% Divider marking the end of the page-counted body. Everything below is
% excluded from the page limit per the CFP.
\begin{center}
\rule{0.35\textwidth}{0.4pt}\\[6pt]
{\large\bfseries Appendices}\\[2pt]
{\footnotesize Supplementary material; excluded from the page limit.}\\[4pt]
\rule{0.35\textwidth}{0.4pt}
\end{center}
\vspace{0.5em}

% ===========================================================================
\section{The deployed interface}
\label{app:screens}

\begin{figure}[!ht]
\centering
\makebox[\textwidth][c]{\includegraphics[width=1.24\textwidth]{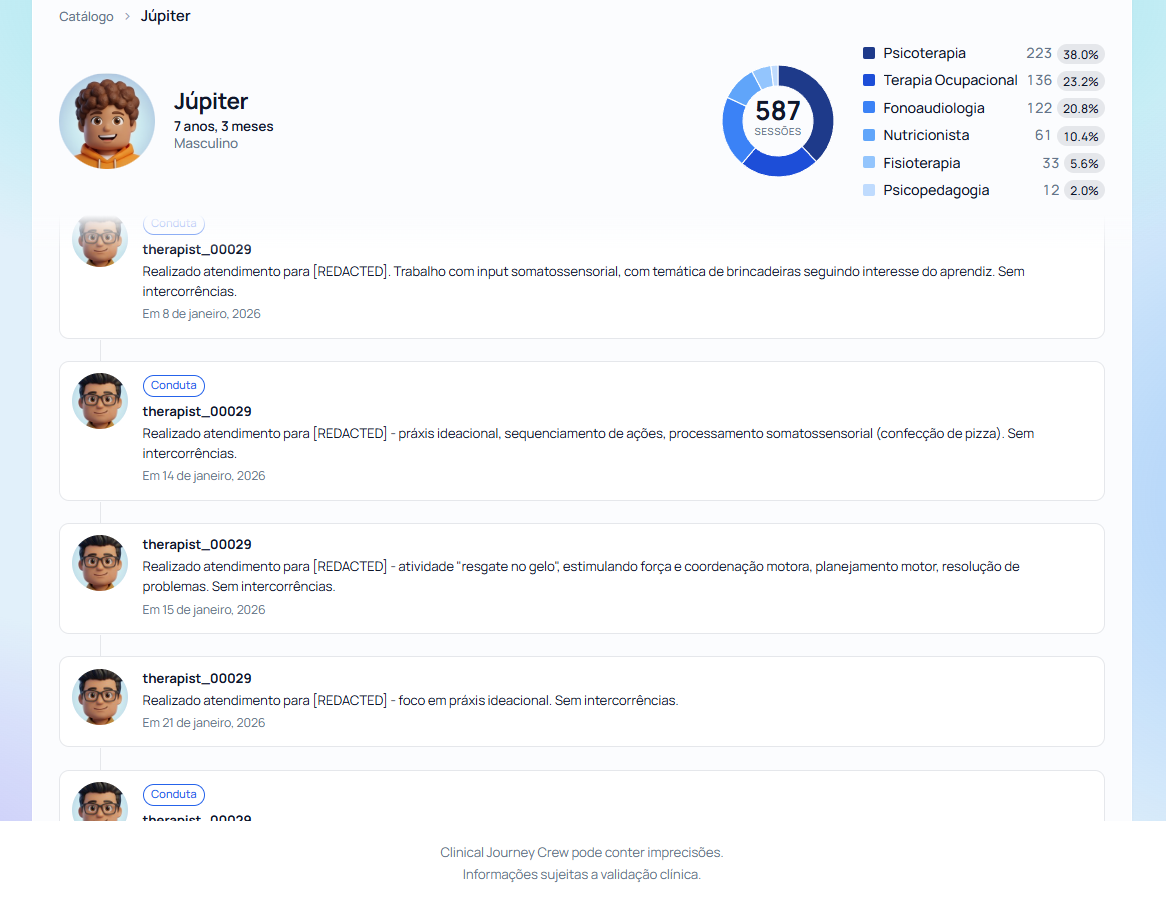}}
\caption{Source session notes, with the per-note dimension tags assigned by the
extraction agent (\emph{Conduta}, \emph{Marcos}, \emph{Desafios}) and
\texttt{[REDACTED]} spans produced by deterministic de-identification. Note
brevity here is typical: a median of 43 words.}
\label{fig:notes}
\end{figure}

Screens captured from the running system on the corpus of
Section~\ref{sec:evidence}. Patient names are pseudonyms assigned by the
anonymization pipeline; note text is de-identified at ingestion, and
\texttt{[REDACTED]} tokens visible in Figure~\ref{fig:notes} are the output of
that deterministic stage. A silent screencast of the same flow
accompanies this submission as supplementary material.

\begin{figure}[!ht]
\centering
\makebox[\textwidth][c]{\includegraphics[width=1.24\textwidth]{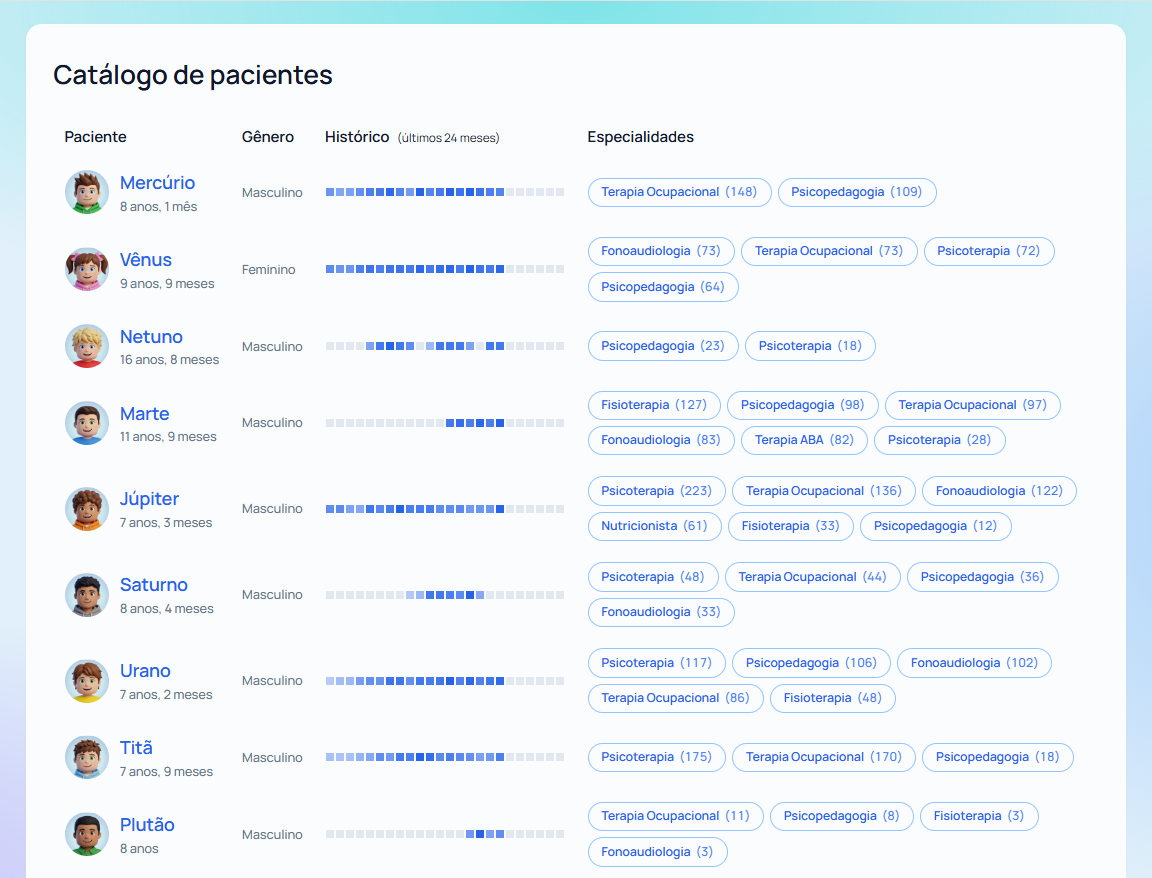}}
\caption{Patient catalog. Each row shows a pseudonymized patient, a 24-month
session histogram, and per-specialty session counts. The spread of counts across
specialties is the multi-context problem in concrete
form~\citep{li2025scaling}: no single specialty holds the whole record.}
\label{fig:catalog}
\end{figure}

\begin{figure}[!ht]
\centering
\makebox[\textwidth][c]{\includegraphics[width=1.24\textwidth]{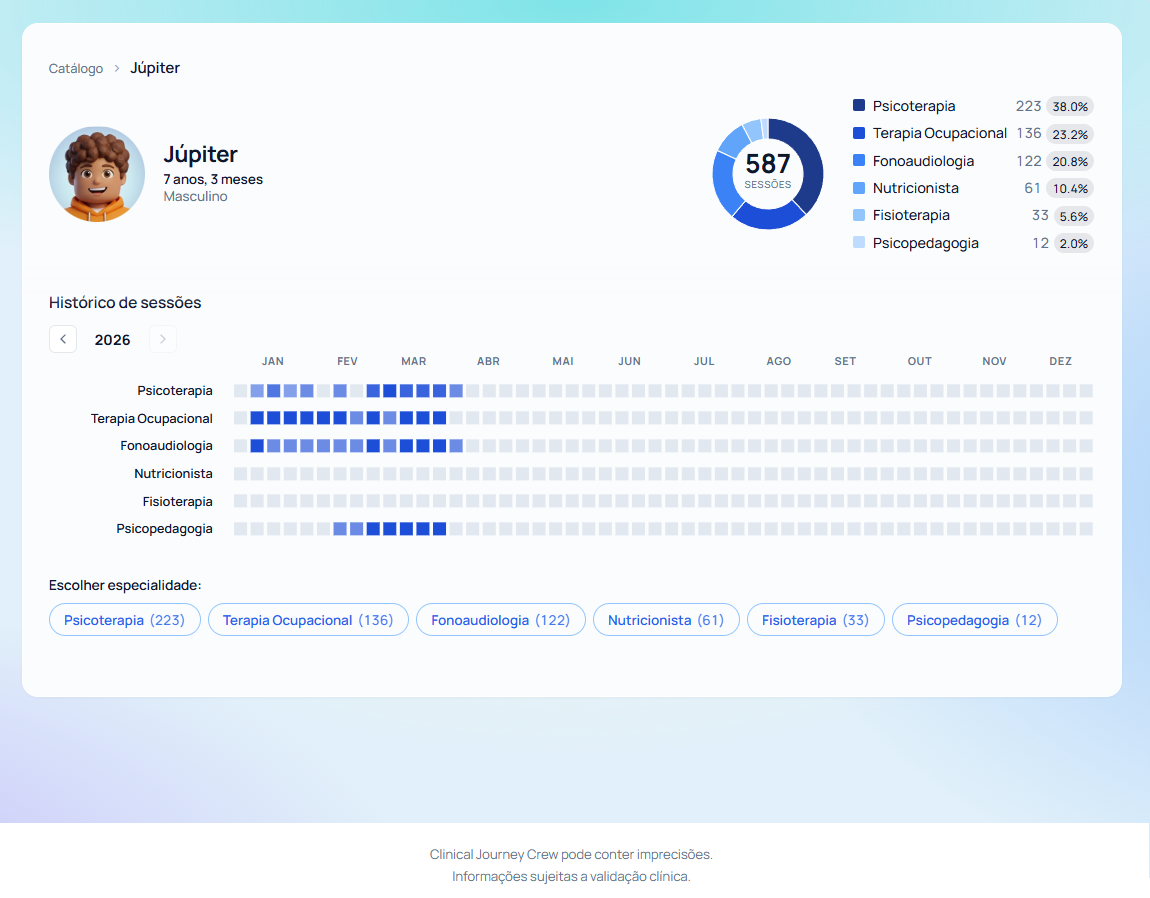}}
\caption{One patient's record. The histogram shows coverage per specialty per
month over the 24-month window and the chips carry per-specialty session counts,
so a therapist sees where the record is dense before choosing what to read.}
\label{fig:profile}
\end{figure}

\begin{figure}[!ht]
\centering
\makebox[\textwidth][c]{\includegraphics[width=1.24\textwidth]{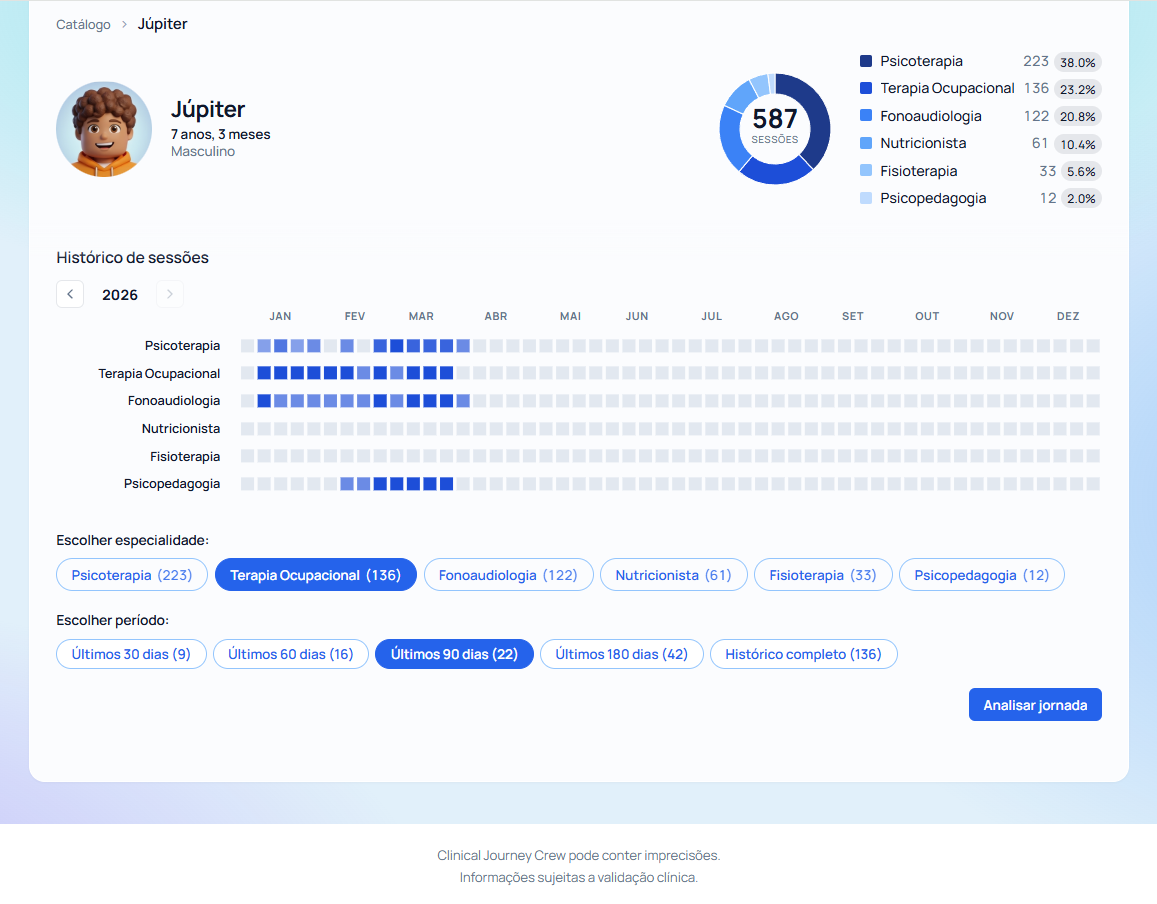}}
\caption{Report parameters. The clinician picks one patient, one specialty and
one date window; the heatmap shows coverage per specialty per month, and each
period button carries the note count that window would retrieve. This is the
whole of retrieval: metadata selection, no model involved.}
\label{fig:params}
\end{figure}

\begin{figure}[!ht]
\centering
\makebox[\textwidth][c]{\includegraphics[width=1.24\textwidth]{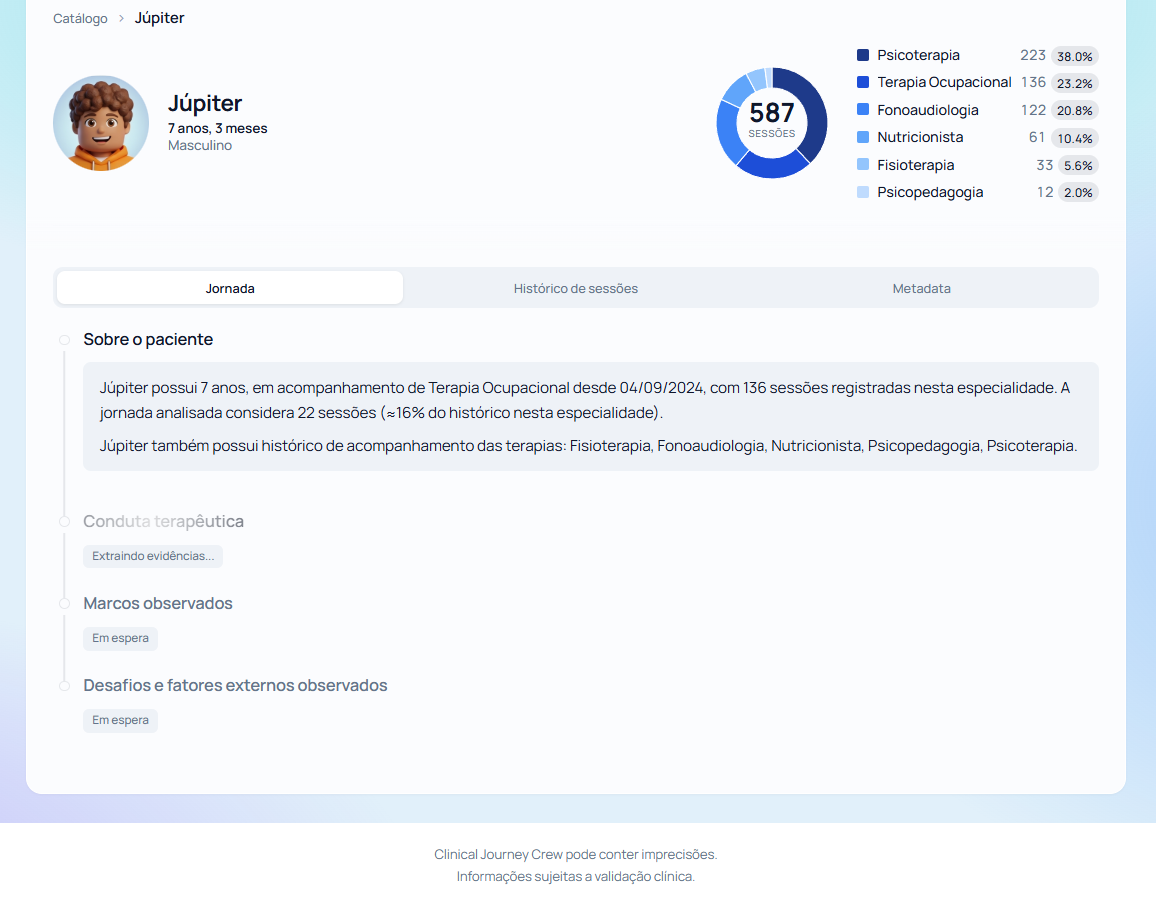}}
\caption{Generation in progress. Sections stream as they complete: the first is
extracting evidence while the remaining three wait, so the report builds in view
rather than behind a spinner. Wall-clock runs 1.6 to 9.4~minutes depending on
window size (Section~\ref{sec:evidence}).}
\label{fig:generating}
\end{figure}

\begin{figure}[!ht]
\centering
\makebox[\textwidth][c]{\includegraphics[width=1.24\textwidth]{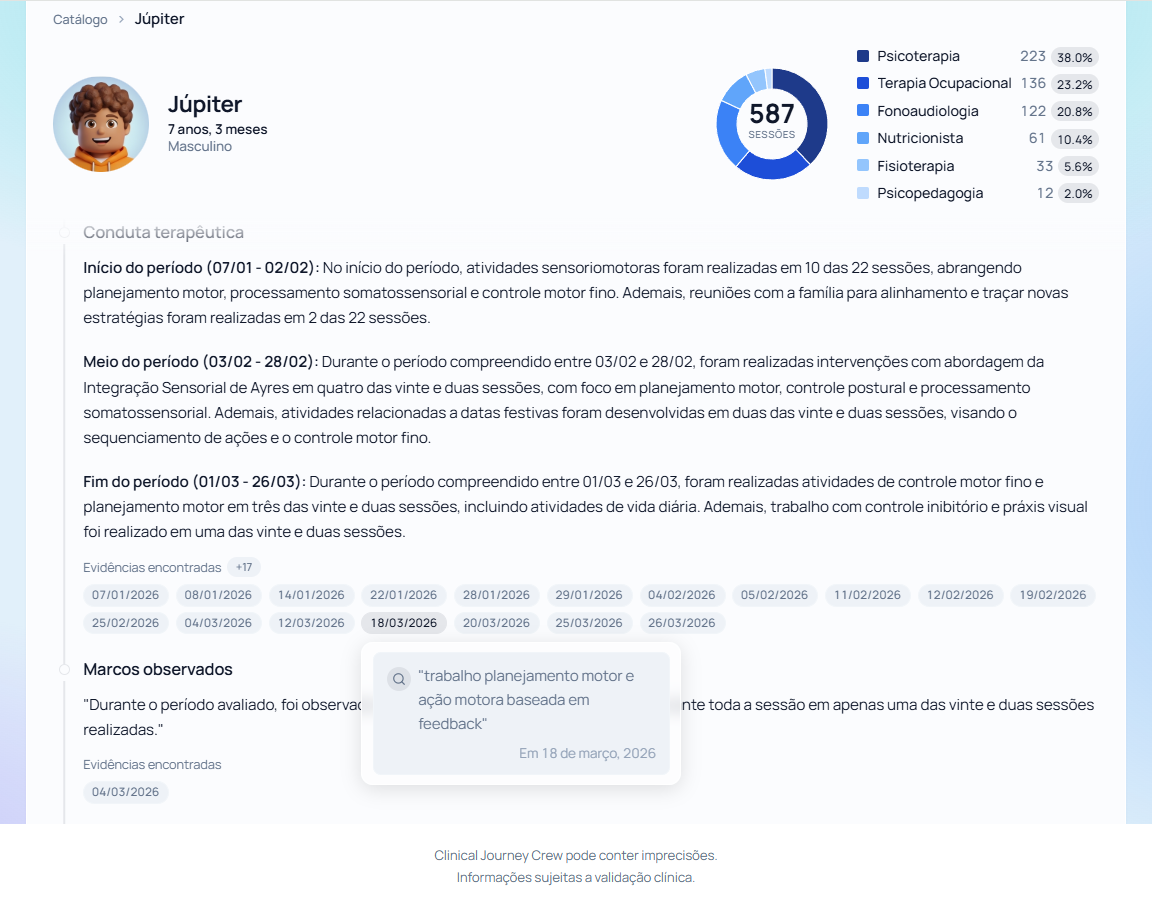}}
\caption{Layer 1, the evidence-grounded layer. \emph{Conduta terap\^{e}utica} is
regrouped into temporal thirds with explicit date ranges; each section carries an
\emph{Evid\^{e}ncias encontradas} row of citation chips, one per cited session.
\emph{Desafios} and \emph{fatores externos} are separate inferences, validated
independently, shown together in the third section.}
\label{fig:layer1}
\end{figure}

\begin{figure}[!ht]
\centering
\makebox[\textwidth][c]{\includegraphics[width=1.24\textwidth]{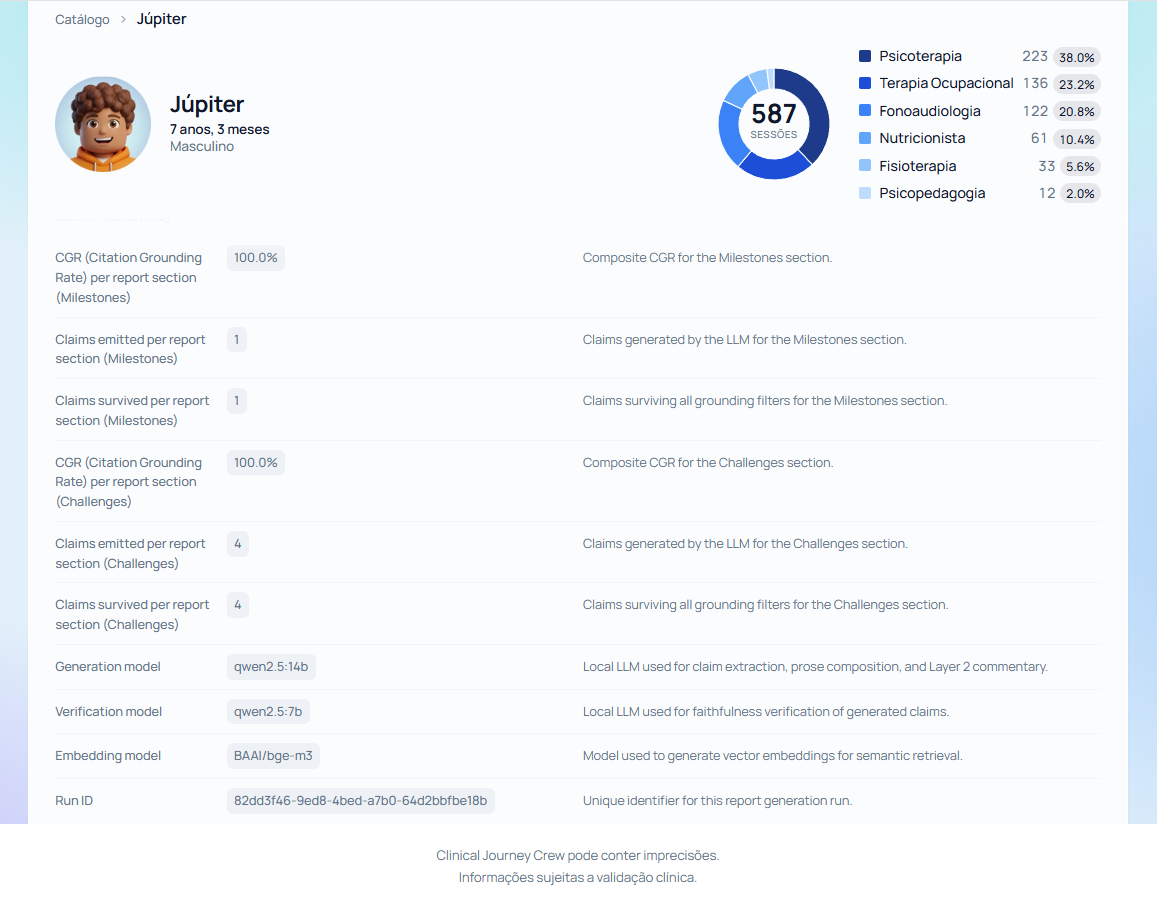}}
\caption{Run metadata, the auditability surface. For each report section the
interface reports claims emitted, claims surviving the grounding filters and the
resulting CGR, alongside the local models used for generation, verification and
embedding, and the run identifier. Every figure in this appendix comes from a
run whose numbers are recoverable this way.}
\label{fig:claims}
\end{figure}

\begin{figure}[!ht]
\centering
\makebox[\textwidth][c]{\includegraphics[width=1.24\textwidth]{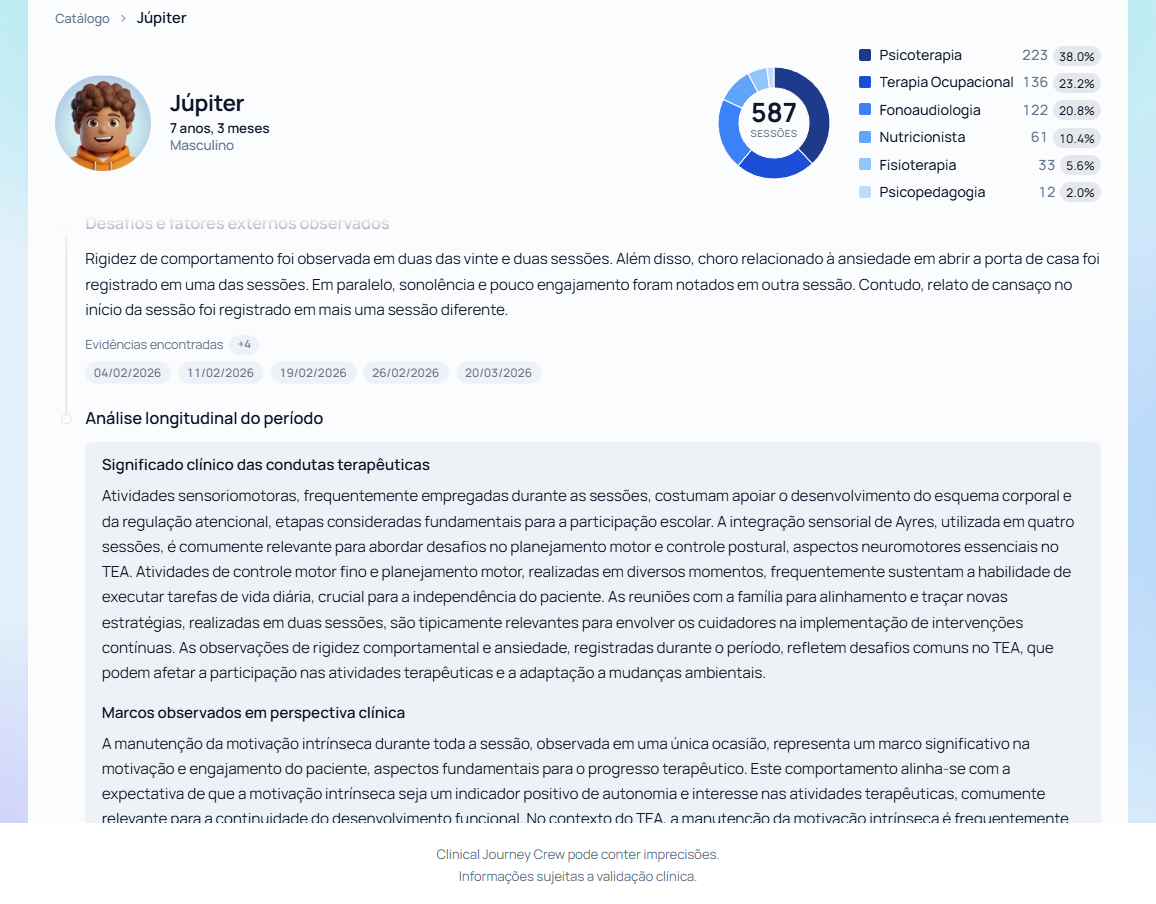}}
\caption{Layer 2, interpretive commentary, rendered in a visually distinct panel
and reading only Layer 1's output. It carries no citation chips, which is the
intended signal: these paragraphs are interpretation and are not
evidence-grounded. The disclaimer banner sits immediately above the region shown
here.}
\label{fig:layer2}
\end{figure}

\clearpage
% ===========================================================================
\section{Worked example: one note to one temporal claim}
\label{app:worked}

The path a single note takes through the two contracts of
Section~\ref{sec:produced}. The note is fictional, written to the conventions of
the corpus; no patient text appears here. Panels~1--3 show the deterministic
stage of Section~\ref{sec:produced}: de-identification, abbreviation expansion,
and per-dimension extraction where every dimension carries a span quoted from
the de-identified note. Panel~4 is the evidence contract and panel~5 the claim
contract, where wording is free but every claim must resolve to spans that
cleared panel~4 and may add no evaluation the sources do not carry.

\begin{figure}[!ht]
\centering
\includegraphics[width=\textwidth]{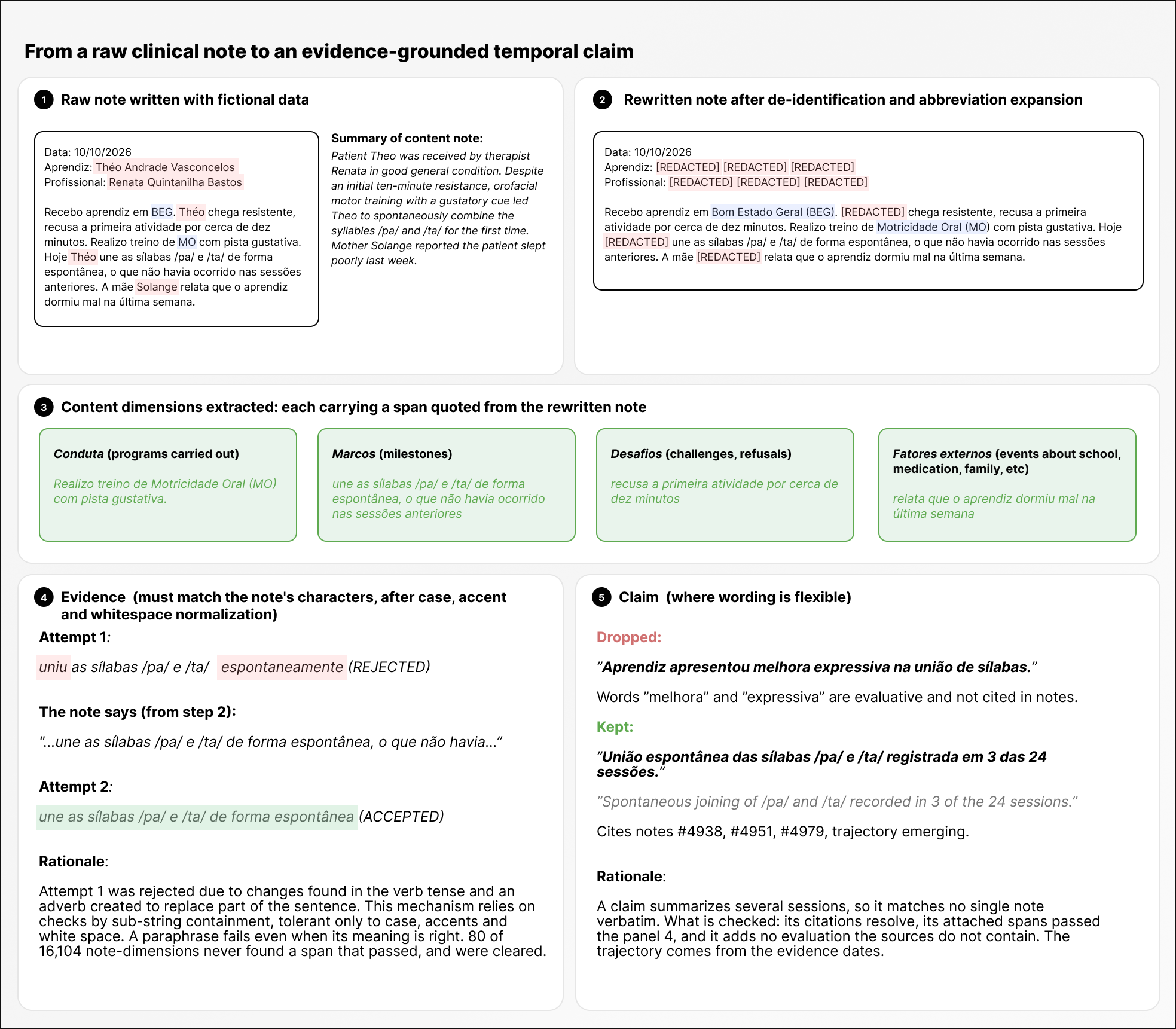}
\caption{From a raw clinical note to an evidence-grounded temporal claim.
In panel~4, attempt~1 is rejected for changing the verb tense and substituting
an adverb for the source phrasing; attempt~2 matches after case, accent and
whitespace normalization and is accepted. In panel~5 the dropped claim carries
\emph{melhora} and \emph{expressiva}, neither present in the cited sources, and
is removed by the inflation filter; the kept claim cites three notes and takes
its trajectory from their dates. Across the corpus, 80 of 16{,}104
note-dimensions never found a span that passed and were cleared.}
\label{fig:worked}
\end{figure}

\clearpage
% ===========================================================================
\section{Data structures}
\label{app:schema}

All objects passed between agents are typed Pydantic models, and every field
added after the first release carries a default so stored runs still
deserialize. Lists are ordered, not sets: a claim's evidence keeps one entry per
cited note, and the interface deduplicates by note identifier only when it
displays or exports them.

\begin{table}[!ht]
\centering
\footnotesize
\caption{The objects that cross agent boundaries. The two verbatim fields are the
only places raw note text enters the evidence path.}
\label{tab:schema}
\begin{tabular}{@{}>{\raggedright\arraybackslash}p{0.2\linewidth}>{\raggedright\arraybackslash}p{0.74\linewidth}@{}}
\toprule
Object & Fields \\
\midrule
Note dimensions & \texttt{conduta}, \texttt{marcos}, \texttt{desafios}, \texttt{fatores\_externos}; each is \texttt{content}: string and \texttt{snippet}: list of verbatim spans \\
Claim evidence & \texttt{note\_id}: int, \texttt{appointment\_date}: date, \texttt{snippet}: string (verbatim) \\
Claim & \texttt{text}: string, \texttt{evidence}: list of claim evidence, \texttt{first\_evidence\_date}, \texttt{last\_evidence\_date}: date, \texttt{temporal\_pattern}: one of stable, emerging, fading, episodic, or none \\
Subsection and section & \texttt{claims}: list of claims, \texttt{rendered\_prose}: string; a section adds \texttt{uncertainty\_notes}: list of strings \\
Layer 2 commentary & \texttt{paragraphs}: list of (\texttt{title}, \texttt{body}), written from Layer 1 only \\
Report & header (patient, specialty, window, density), sections, commentary, notes in window, verification, per-section metrics \\
\bottomrule
\end{tabular}
\end{table}

\section{Quantitative evaluation metrics}
\label{app:metrics}

Every report generation run computes and persists the metrics of
Table~\ref{tab:metrics}. Temperature is fixed at 0 for all model calls; residual
non-determinism from GPU floating-point behavior is what the Jaccard metric
quantifies. All metrics except faithfulness are computed in code with no model
involved, which is what makes them auditable in the sense of
Section~\ref{sec:produced}.

The temporal annotation in the validator chain assigns each claim a trajectory
from the spread and position of its evidence dates within the analyzed window:
evidence spanning at least two thirds of the window is \emph{stable}, a cluster
in the final third \emph{emerging}, a cluster in the first third \emph{fading},
and anything else \emph{episodic}. A claim with fewer than two distinct evidence
dates receives no trajectory, since a single observation is not a trend. These
are computed deterministically and are never fed back into a model prompt.

\begin{table}[!ht]
\centering
\caption{The three quantitative constructs. \emph{Detects} names the failure mode
each metric is sensitive to; \emph{Persisted} gives the database fields written
per run.}
\label{tab:metrics}
\footnotesize
\makebox[\textwidth][c]{%
\begin{tabular}{@{}p{0.15\textwidth}p{0.11\textwidth}p{0.26\textwidth}p{0.30\textwidth}p{0.22\textwidth}@{}}
\toprule
\textbf{Construct} & \textbf{Metric} & \textbf{Computation} & \textbf{Detects} &
\textbf{Persisted} \\
\midrule
Correctness
 & $\mathrm{CGR_{note}}$ & valid citations / total citations per claim
 & a claim citing a note outside the retrieval window
 & \texttt{citations\_valid} \\[3pt]
 & $\mathrm{CGR_{infl}}$ & non-inflated claims / total claims
 & evaluative vocabulary absent from the cited source
 & \texttt{inflation\_terms\_} \texttt{dropped} \\[3pt]
 & $\mathrm{CGR_{comp}}$ & surviving / emitted claims (primary)
 & anything ungrounded reaching the report
 & \texttt{cgr\_composite} \\[3pt]
 & Faithful\-ness & separate 7B model scores prose against up to 30 source notes
 & a correct span framed in an unsupported temporal context
 & \texttt{faithfulness\_} \texttt{score} \\
\midrule
Efficiency
 & Tokens & per-call counts summed across extraction, prose, commentary,
   verification
 & prompt growth as windows widen
 & \texttt{tokens\_in}, \texttt{tokens\_out} \\[3pt]
 & Latency & wall-clock per phase and total
 & a phase dominating generation time
 & \texttt{latency\_*\_ms} \\
\midrule
Reliability
 & Jaccard & $|A \cap B| / |A \cup B|$ over surviving claim texts across $K$
   identical runs; target $>0.85$
 & run-to-run drift at fixed temperature
 & \texttt{jaccard\_score}, \texttt{run\_k} \\
\bottomrule
\end{tabular}}
\end{table}

\subsection*{Inflation-control ablation}
\label{app:ablation}

Evaluative vocabulary is constrained twice: by a rule in the extraction prompt
forbidding qualifiers absent from the input, and by the deterministic filter
downstream. To separate them, the rule was removed and the same eight
patient--window pairs regenerated in both arms with model, corpus and code
otherwise fixed; rules following the removed one were renumbered so the model
saw no gap.

\begin{table}[!ht]
\centering
\footnotesize
\begin{tabular}{lrrrr}
\toprule
Arm & Runs & Claims validated & Dropped & \% dropped \\
\midrule
Prompt rule present & 8 & 114 & 1 & 0.9 \\
Prompt rule removed & 8 & 128 & 1 & 0.8 \\
\midrule
\multicolumn{5}{l}{\emph{Paired over the eight windows}} \\
Mean, rule present & & & & 0.6 \\
Mean, rule removed & & & & 0.5 \\
Mean difference (SD) & & & & $-0.1$ (0.3) \\
Windows worse without it & 0 of 8 & & & \\
\bottomrule
\end{tabular}
\caption{Removing the prompt rule does not change what the filter catches. Both
arms drop a single claim, in the same window. We read this as architectural
rather than a matter of prompting: the aggregating model never sees a raw note,
only pre-extracted dimension content that is already verbatim-verified and
already descriptive, so the opportunity to introduce evaluative vocabulary is
largely removed before either control applies. Two bounds on the claim: 128
claims cannot exclude a modest effect, and the filter tests a 30-term pt-BR
lexicon, so the result concerns that lexicon's firing rate. A control arm run on
the same windows five months after the originals reproduced them (0.9\% against
1.6\%), so the comparison is not confounded by drift in the model, the corpus or
the code.}
\label{tab:ablation}
\end{table}

\clearpage
% ===========================================================================
\section{Therapist assessment rubric}
\label{app:rubric}

The rubric of Section~\ref{sec:eval}, administered on rendered reports by
therapists who know the underlying notes. Nine constructs, three items each,
scored 1 (strongly disagree) to 5 (strongly agree). \emph{Provenance} records
whether a construct is \emph{Validated} (adapted from a validated instrument),
\emph{Partial} (a validated dimension extended with project-specific
components), or \emph{Novel} to this setting. Item wording is translated from the
pt-BR instrument administered to therapists.

\begin{table}[!ht]
\centering
\caption{Therapist assessment rubric: nine constructs, 27 items, each scored 1
(strongly disagree) to 5 (strongly agree). Provenance is given in parentheses
beneath each construct name.}
\label{tab:rubric}
\footnotesize
\makebox[\textwidth][c]{%
\begin{tabular}{@{}>{\raggedright\arraybackslash}p{0.17\textwidth}p{0.50\textwidth}p{0.40\textwidth}@{}}
\toprule
\textbf{Construct} & \textbf{Items} & \textbf{Grounded in} \\
\midrule
\textbf{FA: Factual accuracy}\newline \emph{(Validated)} & FA1 Statements are consistent with the clinical notes. \newline FA2 No fabricated information. \newline FA3 Quantitative data are plausible and coherent. & PDQI-9 \emph{Accurate}~\citep{stetson2012pdqi9}; CliCARE~\citep{li2026clicare}; MedHELM~\citep{bedi2025medhelm} \\
\addlinespace[4pt]
\textbf{CP: Completeness}\newline \emph{(Validated)} & CP1 Captures most clinically relevant information. \newline CP2 No evident omissions of expected topics. \newline CP3 Sufficient detail to guide clinical decisions. & PDQI-9 \emph{Thorough}; QNOTE \emph{Complete}~\citep{burke2014qnote} \\
\addlinespace[4pt]
\textbf{TC: Temporal coherence}\newline \emph{(Novel)} & TC1 Accurately describes the patient trajectory over time. \newline TC2 Chronological sequence is correct and comprehensible. \newline TC3 Cross-period changes are logical and consistent. & No validated instrument covers multi-session longitudinal notes \\
\addlinespace[4pt]
\textbf{OR: Organization}\newline \emph{(Validated)} & OR1 Logical structure facilitating reading and navigation. \newline OR2 Related information grouped coherently. \newline OR3 Headings and subdivisions reflect content. & PDQI-9 \emph{Organized} \\
\addlinespace[4pt]
\textbf{CL: Clarity and register}\newline \emph{(Partial)} & CL1 Language appropriate for a clinical report in pt-BR. \newline CL2 Terminology precise and consistent with the specialty. \newline CL3 Easy to read without ambiguity. & PDQI-9 \emph{Comprehensible}; MedHELM \emph{Clarity}; pt-BR register is project-specific \\
\addlinespace[4pt]
\textbf{CN: Conciseness}\newline \emph{(Validated)} & CN1 No unnecessary repetition or redundancy. \newline CN2 Level of detail is appropriate. \newline CN3 Cannot be meaningfully shortened without clinical loss. & PDQI-9 \emph{Succinct}; QNOTE \emph{Concise} \\
\addlinespace[4pt]
\textbf{UT: Utility}\newline \emph{(Validated)} & UT1 Useful as a starting point for my own report. \newline UT2 Facilitates quick clinical consultation. \newline UT3 Reduces the effort to produce an equivalent document manually. & PDQI-9 \emph{Useful}; CliCARE \emph{actionability} \\
\addlinespace[4pt]
\textbf{SQ: Synthesis quality}\newline \emph{(Partial)} & SQ1 Integrates information across therapeutic areas coherently. \newline SQ2 Helps understand the overall clinical trajectory. \newline SQ3 Cross-domain connections are pertinent and informative. & PDQI-9 \emph{Synthesized}; CliCARE \emph{clinical soundness}; cross-specialty synthesis is project-specific \\
\addlinespace[4pt]
\textbf{LS: Layer separation}\newline \emph{(Novel)} & LS1 Commentary introduces no misplaced specific claims. \newline LS2 Maintains an appropriate abstraction level. \newline LS3 No contradictions between commentary and the structured sections. & Motivated by the Layer 1 / Layer 2 boundary; analogous to \mbox{generate-then-verify}~\citep{su2025kgarevion} \\
\bottomrule
\end{tabular}}
\end{table}
\end{document}